\documentclass[twocolumn]{article}
\usepackage{arxiv}
\usepackage[utf8]{inputenc}
\usepackage[T1]{fontenc}
\usepackage{graphicx}
\usepackage{amsmath,amssymb}
\usepackage{booktabs,multirow}
\usepackage{microtype}
\usepackage{natbib}
\usepackage[hyphens]{url}
\usepackage[hidelinks]{hyperref}
\usepackage{placeins}

\hypersetup{
  pdftitle={Breaking the High-Frequency Transmission Bottleneck of SAM3 for Complex Scene Segmentation},
  pdfauthor={Boyang Hou, Yubin Gu, Wenting Luo, Yijuan Ye, Yuan Meng, Jiayi Ji, Xiaoshuai Sun}
}
\newcommand{\best}[1]{\textbf{#1}}
\newcommand{\second}[1]{\underline{#1}}

\title{Breaking the High-Frequency Transmission\\Bottleneck of SAM3 for Complex Scene Segmentation}
\renewcommand{\shorttitle}{High-Frequency Transmission in SAM3}
\date{}
\author{%
  \large Boyang Hou\textsuperscript{*}, Yubin Gu\textsuperscript{*},
  Wenting Luo, Yijuan Ye, Yuan Meng, Jiayi Ji, Xiaoshuai Sun\textsuperscript{\dag}\\[5pt]
  \normalfont Key Laboratory of Multimedia Trusted Perception and Efficient Computing,\\
  \normalfont Ministry of Education of China, Xiamen University, 361005, P.R. China\\
  \normalfont\texttt{houboyang@stu.xmu.edu.cn, xssun@xmu.edu.cn}\\[3pt]
  \normalfont\small\textsuperscript{*}These authors contributed equally.\qquad
  \textsuperscript{\dag}Corresponding author.
}

\begin{document}
\raggedbottom
\twocolumn[{\maketitle}]

\begin{abstract}
Despite its strong generalization, SAM3 struggles with fine-grained boundaries in complex scenes, particularly for camouflaged and transparent objects. Yet, the factors underlying these difficulties remain underexplored. To fill this gap, we conduct a frequency-domain analysis of SAM3’s feature propagation. Our analysis reveals that boundary-related high-frequency cues remain present in the pretrained encoder but are unevenly transmitted across SimpleFPN branches—a phenomenon we term the \emph{high-frequency transmission bottleneck}. We further observe anomalous background responses associated with high-norm tokens in pretrained Vision Transformers, suggesting that direct frequency compensation may amplify irrelevant activations. Guided by these findings, we propose \textbf{Semantic-guided High-frequency Transmission Restoration}, a parameter-efficient framework with complementary internal and external paths. The internal path extracts structural cues from shallow encoder features and injects semantically filtered responses into deep features before FPN projection. The external path leverages image-domain high-frequency priors to refine high-resolution FPN features. Both paths share a semantic-guided purification mechanism designed to preserve target-relevant structures while mitigating background textures, noise, and anomalous responses. Extensive experiments on camouflaged, glass, and transparent object segmentation datasets demonstrate that our method substantially improves SAM3’s fine-grained segmentation and outperforms competitive baselines.
The code is available at \url{https://github.com/hby123123/SAM3-HFTR}.
\end{abstract}

\section{Introduction}

\begin{figure*}[t]
\centering
\begin{minipage}[t]{0.33\textwidth}
\centering
\includegraphics[height=1.17in]{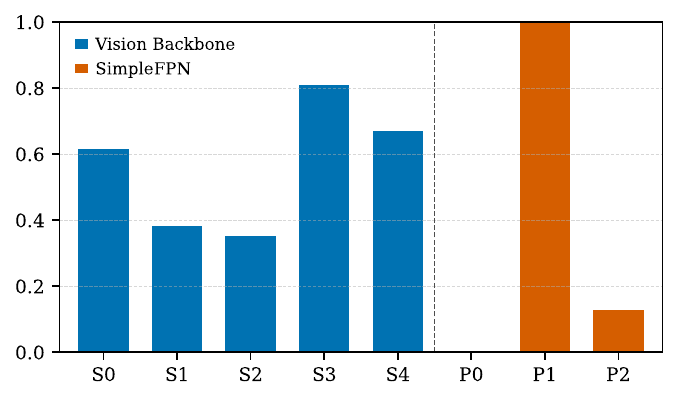}\\
\parbox[t][2\baselineskip]{\linewidth}{\centering\small (a) Boundary-aligned high-frequency responses.}
\end{minipage}
\hfill
\begin{minipage}[t]{0.63\textwidth}
\centering
\includegraphics[height=1.17in]{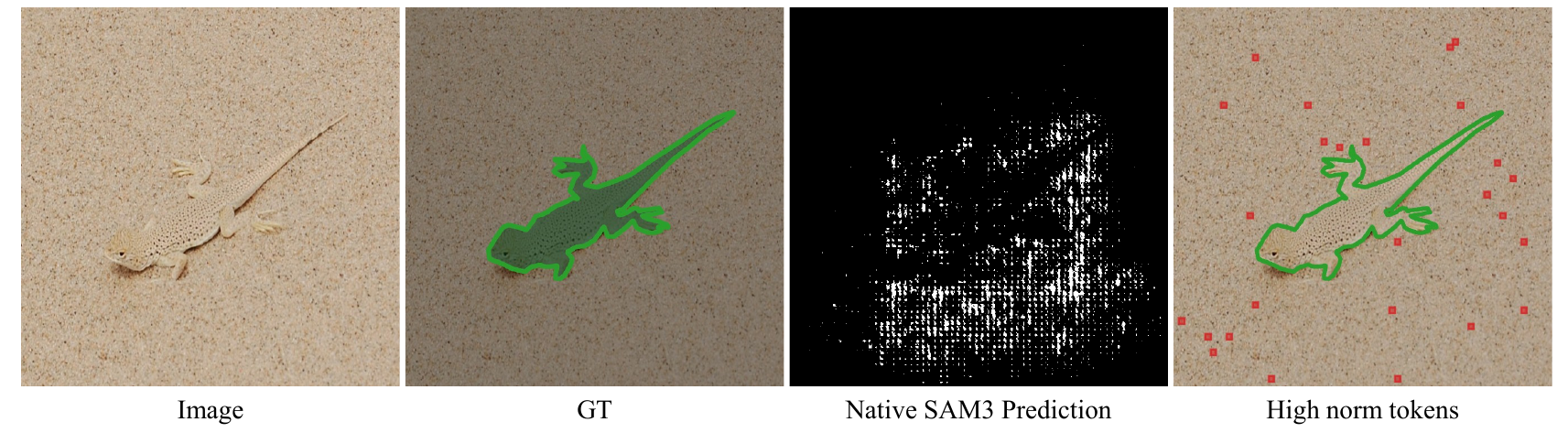}\\
\parbox[t][2\baselineskip]{\linewidth}{\centering\small (b) Anomalous background responses.}
\end{minipage}

\caption{{(a)} Normalized boundary-aligned high-frequency responses across encoder stages ($S_0$--$S_4$) and SimpleFPN branches ($P_0$--$P_2$). {(b)} High-norm tokens in visually homogeneous background regions are associated with anomalous feature responses, suggesting the risk of direct high-frequency injection.}
\label{fig:hf_analysis}

\end{figure*}

Image segmentation is a fundamental problem in computer vision, requiring accurate delineation of object regions and boundaries~\citep{gu2026crackssm, gu2025optical, gu2023orsi}. Recent Segment Anything Model (SAM) variants~\citep{kirillov2023segment,ravi2025sam2,carion2025sam3segmentconcepts}, particularly SAM3, have achieved strong promptable segmentation and zero-shot generalization through large-scale pretraining. Equipped with a powerful visual encoder, SimpleFPN, and decoder modules, SAM3 provides robust semantic localization across diverse object categories. However, its performance degrades in complex scenes involving weak object--background contrast, ambiguous structures, or severe background interference, such as camouflaged and transparent object segmentation. In these cases, predicted masks often fail to align with true physical boundaries.
Given that SAM3 has acquired massive prior knowledge through large-scale pre-training, why does it exhibit limitations in depicting details in complex scenes?

To understand this limitation, we examine the feature transmission pipeline of SAM3. The perception encoder extracts hierarchical representations, while SimpleFPN projects deep semantic features into multi-scale decoder inputs. This design is effective for semantic localization but differs from conventional encoder--decoder architectures~\citep{gu2025acl,gu2026boosting} with explicit shallow-to-deep skip connections. In particular, the decoder primarily receives multi-scale features reconstructed from deep representations through projection and upsampling, rather than directly propagated fine-grained details. Consequently, subtle boundaries and local structures, which are critical for challenging segmentation scenarios, may not be sufficiently preserved during decoding.

High-frequency information is closely associated with fine boundary localization in complex scenes~\citep{sun2024frequencyspatial,cong2023frequency}. This motivates us to examine whether and where boundary-related high-frequency (HF) cues are degraded in SAM3. Specifically, we conduct a frequency-domain energy analysis on hierarchical SAM3 features for camouflaged object detection, measuring HF energy within resolution-aware Gaussian boundary bands and normalizing by the per-image maximum across stages. As illustrated in Fig.~\ref{fig:hf_analysis}(a), considerable boundary-related HF responses remain present even at deep encoder stages, whereas the SimpleFPN branches exhibit pronounced disparities. This relative statistic does not directly measure information retention. On CAMO, the weight-defined nullspace of the frozen $S_4$-to-$P_2$ projection contains 73.11\% of the $S_4$ HF energy, compared with 49.08\% of centered low-frequency (LF) energy. Removing these HF components before recomputing $P_0$ and $P_1$ with $P_2$ fixed reduces boundary IoU (BIoU; 0.5\% image-diagonal band) by 0.300 percentage points without box prompts, versus 0.036 for energy-matched LF removal. Together, these observations suggest restricted and uneven transmission of boundary-relevant HF cues along the backbone-to-decoder pathway, which we term the \emph{high-frequency transmission bottleneck}.

A straightforward remedy is to directly propagate or enhance encoder high-frequency features in the decoding path. However, unconstrained enhancement can be detrimental. Pretrained Vision Transformers may produce high-norm outlier tokens~\citep{darcet2024vision}. As illustrated in Fig.~\ref{fig:hf_analysis}(b), strong feature responses can occur in visually homogeneous background regions, even in the absence of salient local image structures. Such anomalous activations need not correspond to meaningful object boundaries and may be amplified alongside ordinary background textures during direct high-frequency injection, potentially introducing spurious boundaries and false-positive responses. Effective high-frequency restoration thus requires not only structural supplementation but also semantic selection.

To this end, we propose a \textbf{Semantic-guided High-frequency Transmission Restoration} method for SAM3. Our method aims to enhance target-relevant high-frequency structures while preserving the pretrained representation of SAM3. It consists of two complementary paths. First, the \emph{internal path} extracts structure-preserving high-frequency cues from shallow encoder features, filters them under deep semantic guidance, and injects the purified responses into the deep feature before SimpleFPN projection. Second, the \emph{external path} extracts image-domain high-frequency priors from the input image and selectively injects them into high-resolution FPN branches, supplementing structural details in the projected FPN features. Both paths share a semantic-guided purification mechanism, which uses deep semantic prototypes to prioritize target-consistent high-frequency responses while mitigating background textures, noise, and anomalous activations.
To maintain training efficiency and preserve pretrained knowledge, we adopt a parameter-efficient fine-tuning strategy. The main body of the SAM3 perception encoder remains frozen, while the proposed high-frequency restoration modules and lightweight task-specific components are optimized. Extensive experiments on challenging segmentation benchmarks, including camouflaged, glass, and transparent object segmentation datasets, demonstrate that the proposed method consistently improves the fine-grained segmentation capability of SAM3.

\begin{samepage}
The main contributions of this work are:
\begin{itemize}
    \item We identify the high-frequency transmission bottleneck in SAM3, where boundary-related high-frequency cues are unevenly transmitted across SimpleFPN branches, and provide supporting evidence through nullspace analysis and controlled frequency interventions.

    \item We propose a semantic-guided high-frequency transmission restoration method with complementary internal and external paths, which respectively enhance structural cues before FPN projection and supplement high-resolution pyramid features.

    \item We introduce a semantic-guided purification mechanism designed to mitigate background noise and anomalous responses during high-frequency enhancement. Extensive experiments on complex-scene segmentation benchmarks demonstrate consistent improvements over SOTAs.
\end{itemize}
\end{samepage}

\section{Methodology}

\begin{figure*}[t]
\centering
\includegraphics[width=\textwidth]{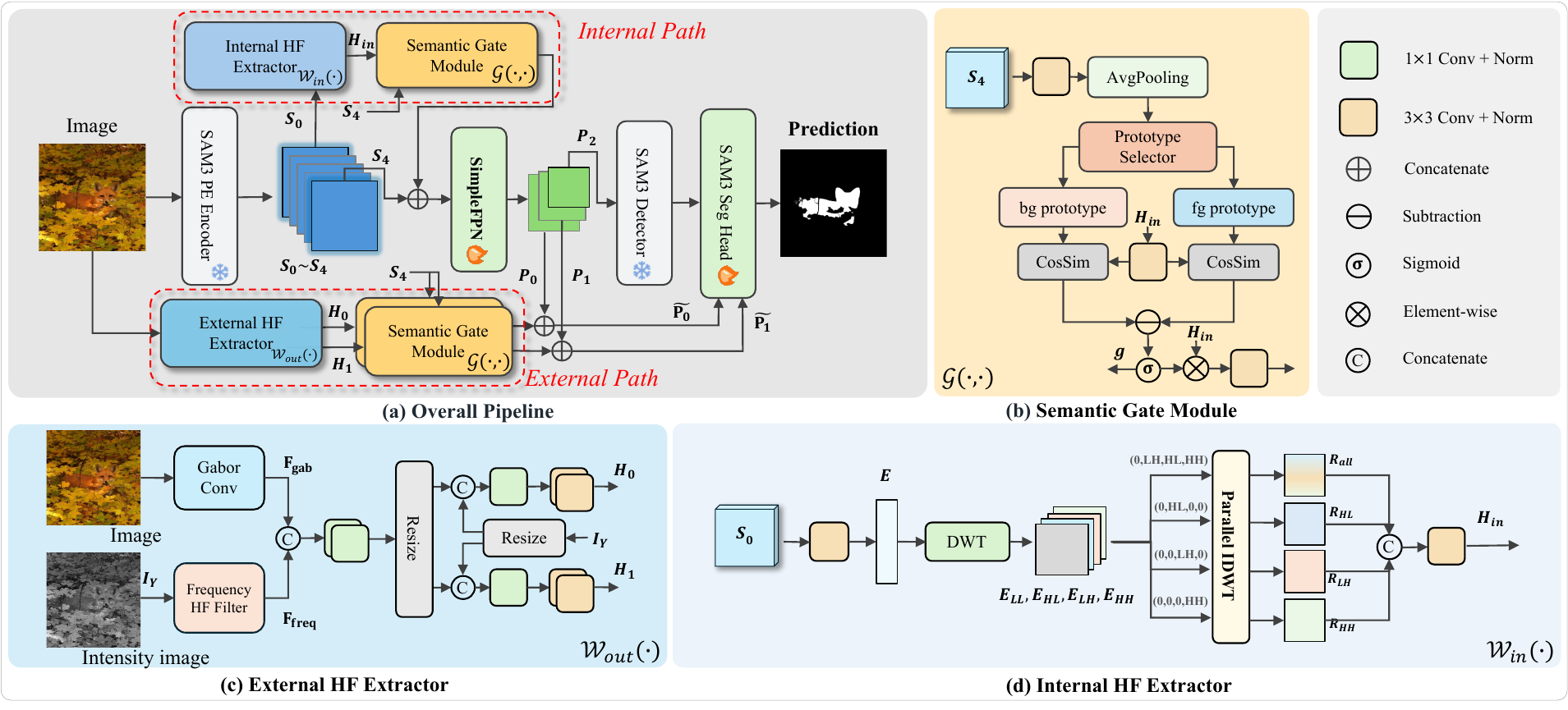}
\caption{Overview of the proposed semantic-guided high-frequency transmission restoration framework.}
\label{fig:pipeline}
\end{figure*}

\subsection{Motivation and Overview of the Framework}

Given an input image $\mathbf{I}\in\mathbb{R}^{H\times W\times 3}$, the pretrained SAM3 image encoder $\phi_{\mathrm{img}}(\cdot)$ extracts hierarchical visual features:
$
\mathcal{S}
=
\left\{
\mathbf{S}_{0},
\ldots,
\mathbf{S}_{4}
\right\}
=
\phi_{\mathrm{img}}(\mathbf{I}),
$
where the shallow feature $\mathbf{S}_{0}$ preserves fine-grained local structures, including textures, edges, and object boundaries, whereas the deep feature $\mathbf{S}_{4}$ encodes more discriminative high-level object semantics. In the original SAM3 pipeline, the SimpleFPN module $\mathcal{F}_{\mathrm{FPN}}(\cdot)$ projects $\mathbf{S}_{4}$ into multi-scale decoding features:
$
\mathcal{P}
=
\left\{
\mathbf{P}_{0},
\mathbf{P}_{1},
\mathbf{P}_{2}
\right\}
=
\mathcal{F}_{\mathrm{FPN}}(\mathbf{S}_{4}).
$
The resulting feature pyramid $\mathcal{P}$ is subsequently processed by the downstream detector and segmentation head to produce the final mask prediction. However, this native pipeline suffers from substantial performance degradation in complex scenes.

Although $\mathbf{S}_{4}$ preserves boundary-related high-frequency cues,
FPN projection and upsampling attenuate these signals, which weakens fine-structure recovery in the decoder. Moreover, directly propagating or amplifying high-frequency signals is unreliable, as high-norm outlier tokens in ViT features may induce spurious activations in background regions. Therefore, high-frequency restoration should not only compensate for missing structural details, but also filter them according to deep object semantics.
Based on this principle, we propose an internal--external dual-path high-frequency restoration framework, as illustrated in Fig.~\ref{fig:pipeline}(a). The framework comprises path-specific high-frequency extractors $\mathcal{W}(\cdot)$, a shared semantic gating module $\mathcal{G}(\cdot,\cdot)$, and lightweight feature adapters $\mathcal{A}(\cdot)$. The internal path recovers high-frequency structural cues from shallow encoder features and injects them into the deep semantic representation before FPN projection, the external path directly extracts native high-frequency information from the input image to refine high-resolution FPN features after projection.

Specifically, the internal path first extracts a candidate high-frequency structural feature from the shallow feature $\mathbf{S}_{0}$:
$
\mathbf{H}_{\mathrm{in}}
=
\mathcal{W}_{\mathrm{in}}(\mathbf{S}_{0}).
$
The candidate feature is subsequently filtered under the semantic guidance of the deep feature $\mathbf{S}_{4}$:
$
\widetilde{\mathbf{H}}_{\mathrm{in}}
=
\mathcal{G}
\left(
\mathbf{S}_{4},
\mathbf{H}_{\mathrm{in}}
\right)
\odot
\mathbf{H}_{\mathrm{in}}
$, where $\odot$ denotes element-wise multiplication. The filtered high-frequency feature is then aligned with the deep feature space and injected into $\mathbf{S}_{4}$ via residual fusion:
$
\widetilde{\mathbf{S}}_{4}
=
\mathbf{S}_{4}
+
\mathcal{A}_{\mathrm{in}}
\left(
\widetilde{\mathbf{H}}_{\mathrm{in}}
\right).
$
The enhanced deep feature is subsequently projected by SimpleFPN to obtain multi-scale decoding features:
$
\mathcal{P}
=
\left\{
\mathbf{P}_{0},
\mathbf{P}_{1},
\mathbf{P}_{2}
\right\}
=
\mathcal{F}_{\mathrm{FPN}}
\left(
\widetilde{\mathbf{S}}_{4}
\right).
$

To compensate for detail loss induced by FPN projection and upsampling, the external path extracts image-domain high-frequency priors for high-resolution branches. It first encodes luminance-based edge and frequency responses into a compact high-frequency representation and transformed into a candidate high-frequency feature by a scale-specific extractor. For each branch $i\in\{0,1\}$, this representation is resized to the resolution of $\mathbf{P}_{i}$ . This feature is then semantically filtered using $\mathbf{S}_{4}$ and residually injected into the corresponding FPN feature:

\begin{equation}
\begin{aligned}
\mathbf{H}_{i}
&=
\mathcal{W}_{\mathrm{out}}^{(i)}
\!\left(
\operatorname{Concat}
\left[
\mathcal{R}_{i}(\mathbf{F}_{\mathrm{b}}),
\mathcal{R}_{i}(\mathbf{I}_{Y})
\right]
\right), \\
\widetilde{\mathbf{P}}_{i}
&=
\mathbf{P}_{i}
+
\mathcal{A}_{\mathrm{out}}^{(i)}
\!\left(
\mathcal{G}(\mathbf{S}_{4},\mathbf{H}_{i})
\odot
\mathbf{H}_{i}
\right),
\quad i\in\{0,1\}.
\end{aligned}
\end{equation}

No external high-frequency information is injected into the low-resolution feature $\mathbf{P}_{2}$, since it has already received structural compensation through the internal path. The enhanced feature pyramid is thus given by
$
\widetilde{\mathcal{P}}
=
\left\{
\widetilde{\mathbf{P}}_{0},
\widetilde{\mathbf{P}}_{1},
\mathbf{P}_{2}
\right\},
$
which is fed into the original prompt-conditioned detector and segmentation head to generate the final mask prediction.

Our method adopts a parameter-efficient fine-tuning strategy. During training, the main body of the pretrained SAM3 encoder remains frozen. Only the proposed high-frequency extractors, semantic gating module, feature adapters, and necessary lightweight trainable components in the original model are optimized. All newly introduced modules are integrated into the original feature stream through residual compensation, without replacing any pretrained components.

In the following, we detail the internal high-frequency transmission recovery mechanism and the external high-frequency supplementation mechanism.

\subsection{Internal High-Frequency Transmission Recovery}

The internal path compensates for high-frequency degradation along the encoder-to-FPN transmission path. It consists of two stages: \emph{structure-preserving high-frequency extraction} and \emph{semantic-guided high-frequency filtering}. Specifically, it extracts structural cues from the shallow encoder feature, filters semantically irrelevant responses under deep semantic guidance, and injects the purified high-frequency feature into the SimpleFPN input via residual fusion, as illustrated in Fig.~\ref{fig:pipeline}~(Internal Path).

\noindent\textbf{(a) Structure-Preserving High-Frequency Extraction.} The shallow encoder feature $\mathbf{S}_{0}$ preserves fine-grained local structures, including edges, weak boundaries, and directional textures. We exploit $\mathbf{S}_{0}$ as the high-frequency source to compensate for the structural information attenuated during feature propagation and FPN projection.
To reduce computational cost, we first employ a pointwise convolution to compress the channel dimension of $\mathbf{S}_{0}$:
$
\mathbf{E}
=
\operatorname{Conv}_{1\times1}(\mathbf{S}_{0}).
$
We then apply a discrete wavelet transform (DWT) to decompose the compact feature $\mathbf{E}$ into one low-frequency approximation subband and three directional high-frequency detail subbands:
\begin{equation}
\left\{
\mathbf{E}_{LL},
\mathbf{E}_{HL},
\mathbf{E}_{LH},
\mathbf{E}_{HH}
\right\}
=
\operatorname{DWT}(\mathbf{E}).
\end{equation}

Here, $\mathbf{E}_{LL}$ represents smooth low-frequency content, whereas $\mathbf{E}_{HL}$, $\mathbf{E}_{LH}$, and $\mathbf{E}_{HH}$ encode directional high-frequency edges and texture details.
To jointly capture holistic high-frequency intensity and orientation-sensitive structural responses, we reconstruct the high-frequency subbands into the spatial domain using the inverse discrete wavelet transform (IDWT). Let $\mathbf{0}$ denote a zero tensor with the same shape as the corresponding wavelet subband. The reconstructed responses are defined as
{\small
\begin{equation}
\begin{aligned}
\mathbf{R}_{\mathrm{all}} &=\operatorname{IDWT}
\left(\mathbf{0}, \mathbf{E}_{HL},\mathbf{E}_{LH},\mathbf{E}_{HH}\right), \\
\mathbf{R}_{HL} &=\operatorname{IDWT}
\left(\mathbf{0}, \mathbf{E}_{HL},\mathbf{0},\mathbf{0}\right), \\
\mathbf{R}_{LH} &= \operatorname{IDWT}
\left(\mathbf{0},\mathbf{0},\mathbf{E}_{LH},\mathbf{0}\right), \\
\mathbf{R}_{HH} &= \operatorname{IDWT}
\left(\mathbf{0},\mathbf{0},\mathbf{0},\mathbf{E}_{HH}\right).
\end{aligned}
\end{equation}
}Here, $\mathbf{R}_{\mathrm{all}}$ captures the overall high-frequency intensity, while $\mathbf{R}_{HL}$, $\mathbf{R}_{LH}$, and $\mathbf{R}_{HH}$ preserve direction-specific responses.
The reconstructed responses are concatenated along the channel dimension and fused by a lightweight fusion $\psi_{\mathrm{f}}(\cdot)$ to obtain the candidate high-frequency feature:
{\small
\begin{equation}
\mathbf{H}_{\mathrm{in}}
=
\mathcal{W}_{\mathrm{in}}(\mathbf{S}_{0})
=
\psi_{\mathrm{f}}
\left(
\operatorname{Concat}
\left[
\mathbf{R}_{\mathrm{all}},
\mathbf{R}_{HL},
\mathbf{R}_{LH},
\mathbf{R}_{HH}
\right]
\right).
\end{equation}
}
The resulting feature $\mathbf{H}_{\mathrm{in}}$ encodes both global high-frequency information and multi-directional structural responses, providing informative boundary cues for fine-grained segmentation in complex scenes.

\noindent\textbf{(b) Semantic-Guided High-Frequency Filtering.}
Although $\mathbf{H}_{\mathrm{in}}$ contains informative object boundaries and structural details, it may also include background textures, local noise, and spurious high-frequency responses caused by anomalous activations. Directly injecting such features into deep semantic representations may amplify background interference and induce false boundary activations. To address this issue, we employ a lightweight semantic gating module $\mathcal{G}(\cdot,\cdot)$, illustrated in Fig.~\ref{fig:pipeline}(b), which selectively filters candidate high-frequency features according to the object semantics encoded in $\mathbf{S}_{4}$.

Specifically, we first aggregate $\mathbf{S}_{4}$ into an $m\times m$ grid of regional representations:
$\mathbf{Z}_{\mathrm{d}} = \operatorname{AdaptiveAvgPool}_{m\times m}(\mathbf{S}_{4}).$
This operation produces $N=m^{2}$ regional tokens. We set $m=12$ in our method. For the $i$-th region, its feature is projected into a $d$-dimensional latent space:
$\mathbf{z}_{i} = \operatorname{Conv}_{1\times1} \left( \mathbf{Z}_{\mathrm{d}}[i] \right), \qquad i=1,\ldots,N.$
The regional semantic token is then obtained by $\ell_{2}$ normalization:
$\mathbf{p}_{i} = \operatorname{Norm}(\mathbf{z}_{i}), \qquad i=1,\ldots,N,$
where $\operatorname{Norm}(\cdot)$ denotes $\ell_{2}$ normalization. The resulting regional semantic token set is denoted as
$\mathcal{T}_{\mathrm{deep}} = \left[ \mathbf{p}_{1}, \ldots, \mathbf{p}_{N} \right] \in \mathbb{R}^{N\times d}.$
Normalization mitigates the influence of high-norm outlier tokens during semantic matching. However, regional response energy must be evaluated before normalization, since normalized tokens have identical magnitudes. We thus define the semantic response energy of the $i$-th region as
$e_{i} = \left\| \mathbf{z}_{i} \right\|_{2}.$
All regions are ranked according to $e_i$. The top $\rho$ fraction of regions is selected as the foreground candidate set $\mathcal{R}_{\mathrm{fg}}$, while the remaining regions form the background candidate set $\mathcal{R}_{\mathrm{bg}}$. We set $\rho=0.3$. The foreground and background semantic prototypes are computed as
\begin{equation}
\begin{aligned}
\mathbf{p}_{\mathrm{fg}}
=
\operatorname{Norm}
\left(
\frac{1}{\left|\mathcal{R}_{\mathrm{fg}}\right|}
\sum_{i\in\mathcal{R}_{\mathrm{fg}}}
\mathbf{p}_{i}
\right),\\
\mathbf{p}_{\mathrm{bg}}
=
\operatorname{Norm}
\left(
\frac{1}{\left|\mathcal{R}_{\mathrm{bg}}\right|}
\sum_{i\in\mathcal{R}_{\mathrm{bg}}}
\mathbf{p}_{i}
\right).
\end{aligned}
\end{equation}

These region-level prototypes provide more stable semantic references than pixel-wise activations and reduce sensitivity to isolated anomalous responses.

Next,  $\mathbf{H}_{\mathrm{in}}$ is projected into the same $d$-dimensional latent space and normalized along the channel dimension:
\begin{equation}
\mathbf{Q}_{\mathrm{in}}
=
\operatorname{Norm}
\left(
\operatorname{Conv}_{1\times1}
\left(
\mathbf{H}_{\mathrm{in}}
\right)
\right).
\end{equation}
For each spatial location $(u,v)$, we compute the cosine similarities between its high-frequency representation and the foreground and background prototypes:
\begin{equation}
\begin{aligned}
s_{\mathrm{fg}}(u,v)
=
\left\langle
\mathbf{Q}_{\mathrm{in}}(u,v),
\mathbf{p}_{\mathrm{fg}}
\right\rangle, \\
s_{\mathrm{bg}}(u,v)
=
\left\langle
\mathbf{Q}_{\mathrm{in}}(u,v),
\mathbf{p}_{\mathrm{bg}}
\right\rangle.
\end{aligned}
\end{equation}
Their difference measures the relative preference for foreground semantics:
$s_{\mathrm{in}}(u,v) = s_{\mathrm{fg}}(u,v) - s_{\mathrm{bg}}(u,v).$

The spatial gate is generated by a scaled sigmoid:
\begin{equation}
\mathbf{G}_{\mathrm{in}}(u,v)
=
\sigma
\left(
\alpha s_{\mathrm{in}}(u,v)
\right),
\end{equation}
where $\alpha$ controls the sharpness of the gating function. The gating map $\mathbf{G}_{\mathrm{in}}$ is spatially aligned with $\mathbf{H}_{\mathrm{in}}$ and broadcast along the channel dimension during feature modulation. The semantically purified high-frequency feature is then obtained as
\begin{equation}
\widetilde{\mathbf{H}}_{\mathrm{in}}
=
\mathbf{G}_{\mathrm{in}}
\odot
\mathbf{H}_{\mathrm{in}},
\end{equation}
where $\odot$ denotes element-wise multiplication.

Finally, a lightweight adapter $\mathcal{A}_{\mathrm{in}}(\cdot)$ aligns the purified feature with the $\mathbf{S}_{4}$ space and injects it via residual fusion:
\begin{equation}
\widetilde{\mathbf{S}}_{4}
=
\mathbf{S}_{4}
+
\mathcal{A}_{\mathrm{in}}
\left(
\widetilde{\mathbf{H}}_{\mathrm{in}}
\right).
\end{equation}
The enhanced deep feature is subsequently fed into SimpleFPN to generate multi-scale decoding features:
$
\mathcal{P}
=
\left\{
\mathbf{P}_{0},
\mathbf{P}_{1},
\mathbf{P}_{2}
\right\}
=
\mathcal{F}_{\mathrm{FPN}}
\left(
\widetilde{\mathbf{S}}_{4}
\right).
$

By combining proposed structure-preserving extraction, se\-man\-tic-guided filtering, and residual injection, the internal path enriches the SimpleFPN input with target-relevant structural cues while keeping the native FPN architecture unchanged. This design effectively mitigates high-frequency degradation before multi-scale feature projection.

\subsection{External High-Frequency Compensation}
Although the internal path enhances deep features before SimpleFPN projection, high-resolution branches $\mathbf{P}_{0}$ and $\mathbf{P}_{1}$ may still lose boundary and texture details during feature projection and decoder upsampling. We therefore introduce an external high-frequency supplementation path that extracts image-domain high-frequency priors from the input image and injects them into high-resolution FPN features.

As illustrated in Fig.~\ref{fig:pipeline}~(c), given an input image $\mathbf{I}\in\mathbb{R}^{H\times W\times 3}$, we first convert it to its luminance component $\mathbf{I}_{Y}$, which provides intensity-sensitive cues for edge and texture extraction. We then compute Gabor responses from the input image and frequency-domain high-frequency responses from its luminance component:
\begin{equation}
\mathbf{F}_{\mathrm{gab}}
=
\mathcal{B}_{\mathrm{gab}}(\mathbf{I}),
\qquad
\mathbf{F}_{\mathrm{freq}}
=
\mathcal{F}_{\mathrm{hf}}(\mathbf{I}_{Y}),
\end{equation}
where $\mathcal{B}_{\mathrm{gab}}(\cdot)$ denotes multi-orientation Gabor filtering, and $\mathcal{F}_{\mathrm{hf}}(\cdot)$ denotes frequency-domain high-frequency extraction. The two responses are fused by a lightweight encoder:
\begin{equation}
\mathbf{F}_{\mathrm{b}}
=
\mathcal{E}_{\mathrm{hf}}
\left(
\operatorname{Concat}
\left[
\mathbf{F}_{\mathrm{gab}},
\mathbf{F}_{\mathrm{freq}}
\right]
\right).
\end{equation}

For each high-resolution branch $i\in\{0,1\}$, we resize $\mathbf{F}_{\mathrm{b}}$ and $\mathbf{I}_{Y}$ to the spatial resolution of $\mathbf{P}_{i}$, and use a scale-specific extractor $\mathcal{W}_{\mathrm{out}}^{(i)}(\cdot)$ to generate a candidate high-frequency feature:
\begin{equation}
\mathbf{H}_{i}
=
\mathcal{W}_{\mathrm{out}}^{(i)}
\left(
\operatorname{Concat}
\left[
\mathcal{R}_{i}(\mathbf{F}_{\mathrm{b}}),
\mathcal{R}_{i}(\mathbf{I}_{Y})
\right]
\right),
i\in\{0,1\},
\end{equation}
where $\mathcal{R}_{i}(\cdot)$ resizes its input to the resolution of the $i$-th FPN branch. Thus, $\mathbf{H}_{0}$ and $\mathbf{H}_{1}$ are spatially aligned with $\mathbf{P}_{0}$ and $\mathbf{P}_{1}$, respectively.
 Since image-domain high-frequency features may also contain background textures, noise, and spurious boundaries, we reuse the semantic gating module $\mathcal{G}(\cdot,\cdot)$ to filter them with deep semantic guidance from $\mathbf{S}_{4}$:
\begin{equation}
\mathbf{G}_{i}
=
\mathcal{G}
\left(
\mathbf{S}_{4},
\mathbf{H}_{i}
\right),
\widetilde{\mathbf{H}}_{i}
=
\mathbf{G}_{i}
\odot
\mathbf{H}_{i},
\quad
i\in\{0,1\},
\end{equation}

The semantic gate retains foreground-consistent responses while suppressing background-related activations, following the same prototype construction as the internal path.

Finally, the purified features are aligned and injected into their corresponding FPN branches through residual fusion:
\begin{equation}
\widetilde{\mathbf{P}}_{i}
=
\mathbf{P}_{i}
+
\mathcal{A}_{\mathrm{out}}^{(i)}
\left(
\widetilde{\mathbf{H}}_{i}
\right),
\qquad
i\in\{0,1\}.
\end{equation}
We do not enhance $\mathbf{P}_{2}$ with external priors, as it is generated from the internally enhanced feature $\widetilde{\mathbf{S}}_{4}$ and its low resolution is unsuitable for preserving fine image-domain details. The enhanced feature pyramid is thus
$
\widetilde{\mathcal{P}}
=
\left\{
\widetilde{\mathbf{P}}_{0},
\widetilde{\mathbf{P}}_{1},
\mathbf{P}_{2}
\right\}.
$

By directly injecting semantically filtered image-domain high-frequency priors, the external path restores boundary and texture details lost during FPN projection and upsampling. Together with the internal path, it improves high-frequency structure preservation throughout the SAM3 feature hierarchy.

\subsection{Optimization Objective}
 We employ a weighted combination of binary cross-entropy (BCE) loss and IoU loss as the primary segmentation objective:
\begin{equation}
\mathcal{L}_{\mathrm{main}}=\lambda_{\mathrm{bce}}\mathcal{L}_{\mathrm{bce}}+\lambda_{\mathrm{iou}}\mathcal{L}_{\mathrm{iou}}.
\end{equation}
To encourage the semantic gates to emphasize target boundaries while suppressing background responses, we introduce a multi-scale gate supervision loss. Let $\mathcal{S}_{\mathrm{g}}=\{\mathrm{in},0,1\}$ denote the three gating maps. For each scale $s\in\mathcal{S}_{\mathrm{g}}$, the ground-truth mask is resized to the corresponding resolution, from which a boundary region $\mathcal{E}_{s}$ and a far-background region $\mathcal{F}_{s}$ are constructed using morphological dilation and erosion.
The gate loss encourages high boundary responses, low far-background responses, and a boundary-background margin.

{\small
\begin{equation}
\mathcal{L}_{\mathrm{msg}}
=
\sum_{s\in\mathcal{S}_{\mathrm g}}
\Bigl(
\lambda_{\mathrm{pos}}\mathcal{L}_{\mathrm{pos}}^{s}
+
\lambda_{\mathrm{bg}}\mathcal{L}_{\mathrm{bg}}^{s}
+
\lambda_{\mathrm{margin}}\mathcal{L}_{\mathrm{margin}}^{s}
\Bigr).
\end{equation}
}
The overall training objective is
\begin{equation}
\mathcal{L}_{\mathrm{total}} = \mathcal{L}_{\mathrm{main}} + \lambda_{\mathrm{msg}} \mathcal{L}_{\mathrm{msg}}.
\end{equation}

\section{Experiments}

\begin{table*}[!t]
\centering
\caption{Quantitative comparison with recent representative camouflaged-object detection methods.}
\label{tab:main_results}

\small
\setlength{\tabcolsep}{1mm}
\begin{tabular*}{\textwidth}{@{\extracolsep{\fill}}lcccccccccccc@{}}
\toprule
\multirow{2}{*}{Method}
& \multicolumn{4}{c}{CAMO}
& \multicolumn{4}{c}{COD10K}
& \multicolumn{4}{c}{NC4K} \\
\cmidrule(lr){2-5}\cmidrule(lr){6-9}\cmidrule(lr){10-13}
& $S_m{\uparrow}$ & $F_\beta^w{\uparrow}$ & $E_\phi{\uparrow}$ & $M{\downarrow}$
& $S_m{\uparrow}$ & $F_\beta^w{\uparrow}$ & $E_\phi{\uparrow}$ & $M{\downarrow}$
& $S_m{\uparrow}$ & $F_\beta^w{\uparrow}$ & $E_\phi{\uparrow}$ & $M{\downarrow}$ \\
\midrule

FocusDiffuser~\citep{zhao2024focusdiffuser}
& 0.881 & 0.851 & 0.939 & 0.042
& 0.875 & 0.809 & 0.939 & 0.020
& 0.891 & 0.854 & 0.940 & 0.029 \\

FSEL~\citep{sun2024frequencyspatial}
& 0.885 & 0.851 & 0.942 & 0.040
& 0.873 & 0.800 & 0.928 & 0.021
& 0.892 & 0.853 & 0.941 & 0.030 \\

CamoFormer~\citep{yin2024camoformer}
& 0.872 & 0.823 & 0.929 & 0.046
& 0.869 & 0.781 & 0.932 & 0.023
& 0.892 & 0.848 & 0.939 & 0.030 \\

ARM~\citep{chen2025adaptive}
& 0.885 & 0.817 & 0.917 & 0.048
& \second{0.901} & 0.825 & 0.921 & 0.020
& \second{0.904} & 0.837 & 0.921 & 0.034 \\

ESCNet~\citep{ye2025escnet}
& 0.871 & 0.843 & 0.934 & 0.044
& 0.873 & 0.804 & 0.939 & 0.021
& 0.892 & 0.859 & 0.941 & 0.028 \\

SAM-TTT~\citep{yu2025samttt}
& 0.868 & 0.838 & 0.935 & 0.045
& 0.874 & 0.805 & 0.942 & 0.027
& 0.884 & 0.837 & 0.943 & 0.031 \\

FGSA-Net~\citep{zhang2025frequency}
& \second{0.889} & \second{0.853} & \second{0.944} & \second{0.036}
& 0.891 & \second{0.828} & \second{0.952} & \second{0.016}
& \second{0.904} & \second{0.874} & \second{0.951} & \second{0.023} \\

Ours
& \best{0.916} & \best{0.879} & \best{0.952} & \best{0.032}
& \best{0.929} & \best{0.889} & \best{0.967} & \best{0.013}
& \best{0.928} & \best{0.903} & \best{0.958} & \best{0.022} \\
\bottomrule
\end{tabular*}
\end{table*}

\subsection{Datasets and Implementation Details}
We evaluated the model's performance on object segmentation benchmarks for three complex scenarios, including camouflaged targets and transparent/glass targets. For camouflaged-object segmentation~(COS), we follow the standard protocol~\citep{fan2022concealed}. The training set comprises 3,040 images from COD10K-Train~\citep{fan2020camouflaged} and 1,000 images from CAMO-Train~\citep{le2019anabranch}, with evaluation performed on CAMO-Test, COD10K-Test, and NC4K~\citep{lv2021simultaneously}.

We also evaluate generalization to transparent and reflective scenes on GDD and Trans10K-Stuff. GDD~\citep{mei2020don} contains 3,916 glass surface images, using 2,980 for training and 936 for testing. Trans10K~\citep{xie2020segmenting,xie2021segmenting} contains 10,428 transparent object images, and we train, validate, and test under the Trans10K-Stuff setting.

All models are initialized from SAM3~\citep{carion2025sam3segmentconcepts} and trained with an input resolution of $1008{\times}1008$ for 60 epochs using AdamW and cosine learning-rate decay, with a batch size of 8. The image encoder and detector are frozen, while SimpleFPN, the segmentation head, and the proposed repair modules are optimized. Unless otherwise specified, all ablation experiments use the same training configuration.

\begin{figure*}[!t]
\centering
\includegraphics[width=1\textwidth]{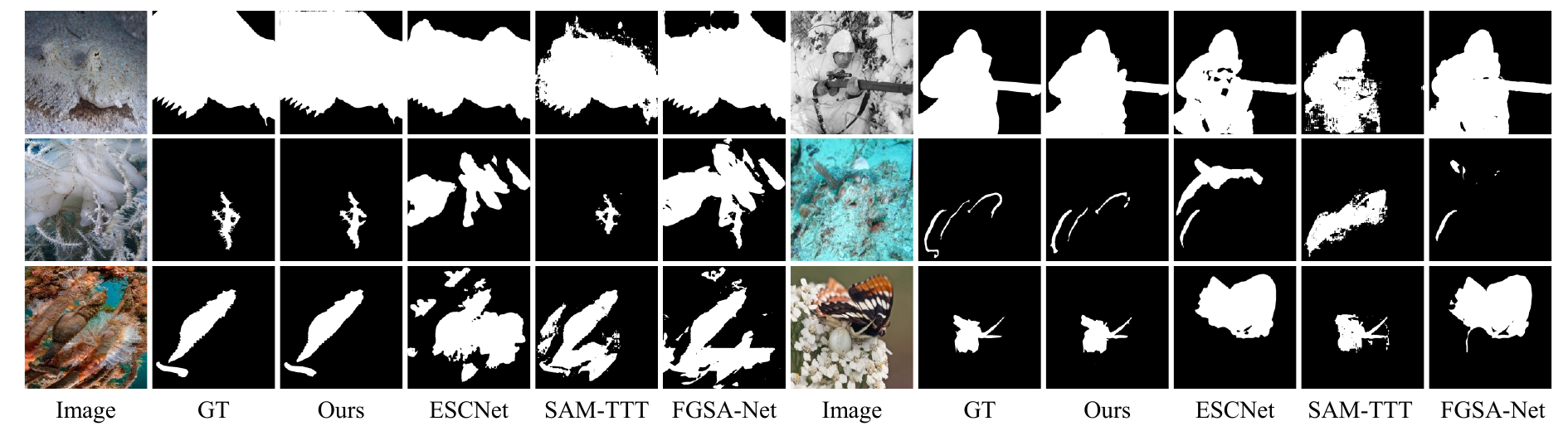}

\caption{Qualitative comparison with recently proposed camouflaged object detection methods.}

\label{fig:qual}
\end{figure*}

\subsection{Comparison with State-of-the-Art Methods}
Table~\ref{tab:main_results} reports the comparison on the COD task. Our method consistently outperforms recent approaches across three datasets. Compared with the strongest frequency-aware baseline, FGSA-Net, it achieves particularly notable gains on COD10K, improving $S_m$, $F_\beta^w$, and $E_\phi$ by $0.038$, $0.061$, and $0.015$, respectively, while reducing MAE from $0.016$ to $0.013$. As reported in Tables~\ref{tab:gdd_results} and~\ref{tab:trans10k_stuff_results}, our method also performs well on glass and transparent object segmentation: it achieves the best overall results on GDD, and obtains the highest IoU and $F_\beta^w$ on Trans10K-Stuff while achieving the best MAE and BER. These results demonstrate the effectiveness and generalizability of our method across three challenging scenarios.

Fig.~\ref{fig:qual} provides qualitative comparisons under challenging conditions, including weak boundaries, low foreground--background contrast, fragmented structures, and thin regions. Our method produces more complete object regions, preserves finer boundary structures, and suppresses background interference more effectively than competing approaches. Notably, it remains robust in extremely complex COS scenes, where object appearance closely resembles the surrounding environment. The visual results further illustrate the complementary effects of internal restoration and external compensation in recovering structural integrity and refining details degraded during feature projection and upsampling.

\begin{table}[!t]
\centering
\caption{Comparison with representative recent glass surface segmentation
methods on the GDD dataset.}
\label{tab:gdd_results}
\small
\setlength{\tabcolsep}{2.0pt}
\begin{tabular*}{\linewidth}
{@{\extracolsep{\fill}}lcccc@{}}
\toprule
Method
& IoU$\uparrow$
& $F_{\beta}^{w}\uparrow$
& M$\downarrow$
& BER$\downarrow$ \\
\midrule
GhostingNet~\citep{yan2024ghostingnet}
& 0.893
& 0.943
& 0.054
& 5.13 \\
C-LPMoE-u~\citep{sun2025controllable}
& \second{0.923}
& 0.953
& 0.039
& 3.77 \\
C-LPMoE-b~\citep{sun2025controllable}
& 0.922
& 0.952
& \second{0.037}
& \second{3.58} \\
GlassWizard~\citep{li2025glasswizard}
& 0.921
& \second{0.961}
& 0.041
& 3.86 \\
MSNet~\citep{cheng2026multi}
& 0.915
& 0.955
& 0.043
& 4.17 \\
\textbf{Ours}
& \best{0.940}
& \best{0.976}
& \best{0.031}
& \best{3.01} \\
\bottomrule
\end{tabular*}
\end{table}

\begin{table}[!t]
\centering
\caption{Comparison results of transparent object segmentation methods on the
Trans10K-Stuff dataset.}
\label{tab:trans10k_stuff_results}
\small
\setlength{\tabcolsep}{2.0pt}
\begin{tabular*}{\linewidth}
{@{\extracolsep{\fill}}lcccc@{}}
\toprule
Method
& IoU$\uparrow$
& $F_{\beta}^{w}\uparrow$
& M$\downarrow$
& BER$\downarrow$ \\
\midrule
Trans2Seg~\citep{xie2021segmenting}
& 0.750
& 0.767
& 0.124
& 10.73 \\
PGSNet~\citep{yu2022progressive}
& 0.898
& 0.917
& 0.042
& 4.39 \\
DDP~\citep{ji2023ddp}
& 0.906
& 0.954
& 0.044
& 3.92 \\
GlassWizard~\citep{li2025glasswizard}
& \second{0.928}
& \second{0.965}
& \second{0.030}
& \second{3.04} \\
\textbf{Ours}
& \best{0.932}
& \best{0.969}
& \best{0.028}
& \best{2.91} \\
\bottomrule
\end{tabular*}
\end{table}

\begin{figure*}[!t]
\centering
\includegraphics[width=1\textwidth]{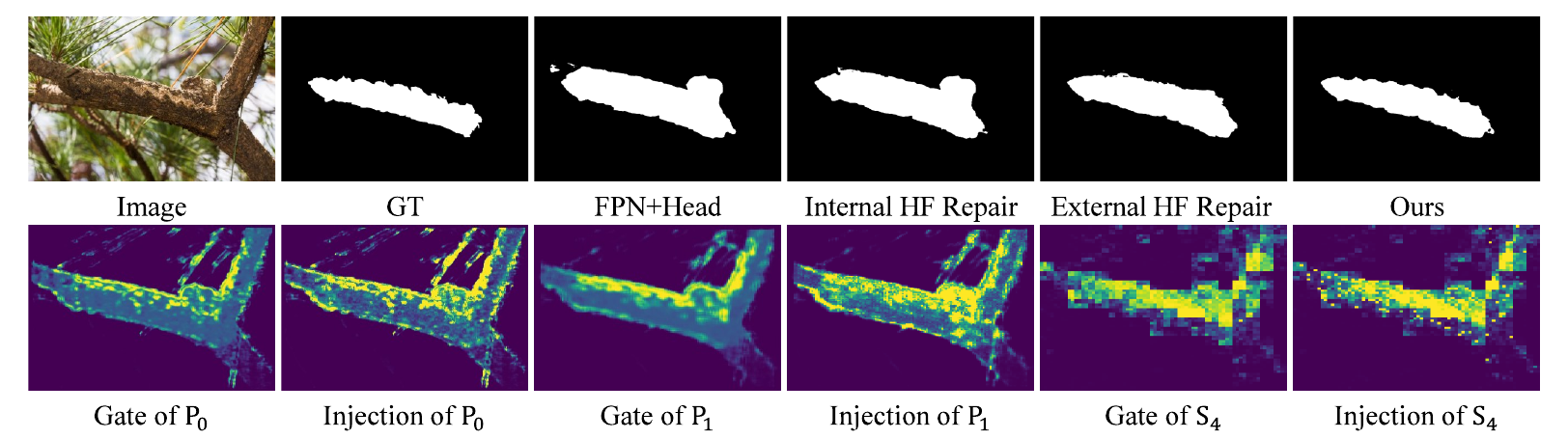}

\caption{Visualization of different ablation configurations on COD tasks and visualization of gate and injection energy.}

\label{fig:ablation-vis}
\end{figure*}

\subsection{Ablation Study}
\noindent\textbf{Component analysis.}
To assess the contribution of each component, we conduct ablation experiments on CAMO by progressively introducing internal high-frequency restoration, external high-frequency compensation, and semantic-guided gate supervision via $\mathcal{L}_{msg}$. As reported in Table~\ref{tab:ablation}, the head-only baseline achieves an $S_m$\slash\,$F_\beta^w$\slash\,$E_\phi$\slash\,MAE of 0.887/0.827/0.921/0.047. Jointly tuning SimpleFPN and the prediction head improves these metrics to 0.903/0.859/0.937/0.038, demonstrating that adapting the encoder-to-decoder feature transmission path is important for transferring SAM3 to boundary-sensitive segmentation. Incorporating internal restoration further improves the results to 0.909/0.863/0.946/0.035, validating the effectiveness of recovering structural high-frequency cues before FPN projection. External compensation provides additional gains by restoring details in high-resolution FPN features. Among the evaluated injection levels, applying compensation to $\mathbf{P}_1$ performs better than applying it to $\mathbf{P}_0$, suggesting that $\mathbf{P}_1$ offers a more favorable balance between semantic reliability and spatial detail. When all components are combined, the full model achieves the best overall performance with only 5.4M trainable parameters. Removing $\mathcal{L}_{msg}$ causes a consistent performance degradation, confirming that explicit gate supervision is necessary to distinguish target-relevant structures from background textures and noise. Overall, these results show that internal restoration, external compensation, and semantic-guided purification contribute complementary improvements.

\begin{table}[!t]
\centering
\caption{Ablation study of key components on CAMO for COD. \#P denotes the number of trainable parameters (M).}
\label{tab:ablation}
\small
\setlength{\tabcolsep}{4pt}
\begin{tabular*}{\linewidth}{@{\extracolsep{\fill}}lccccc@{}}
\toprule
\multirow{2}{*}{Variant}
& \multirow{2}{*}{\#P.}
& \multicolumn{4}{c}{CAMO} \\
\cmidrule(lr){3-6}
&& $S_m\uparrow$ & $F_\beta^w\uparrow$ & $E_\phi\uparrow$ & $M\downarrow$ \\
\midrule
SAM3 + Head & 1.7
& 0.887 & 0.827 & 0.921 & 0.047 \\
SAM3 + FPN + Head & 3.9
& 0.903 & 0.859 & 0.937 & 0.038 \\
+ Internal HF Repair & 5.0
& 0.909 & 0.863 & 0.946 & 0.035 \\
+ Ext. HF @ $\mathbf{P}_0$ only & 5.3
& 0.908 & 0.854 & 0.944 & 0.036 \\
+ Ext. HF @ $\mathbf{P}_1$ only & 5.3
& 0.915 & 0.856 & 0.946 & 0.034 \\
Ours w/o $\mathcal{L}_{msg}$ & 5.4
& 0.908 & 0.854 & 0.945 & 0.036 \\
Ours & 5.4
& \best{0.916} & \best{0.879} & \best{0.952} & \best{0.032} \\
\bottomrule
\end{tabular*}
\end{table}
\begin{table}[t]
\centering
\caption{Comparison with the SAM-Adapter approach.}
\label{tab:sam_adapter}
\setlength{\tabcolsep}{0.7pt}

\small
\begin{tabular*}{\linewidth}{@{\extracolsep{\fill}}lcccccccc@{}}
\toprule
\multirow{2}{*}{Method}
& \multicolumn{4}{c}{CAMO}
& \multicolumn{4}{c}{COD10K} \\
\cmidrule(lr){2-5}
\cmidrule(lr){6-9}
& $S_m\uparrow$ & $F_\beta^w\uparrow$ & $E_{\phi}\uparrow$ & $M\downarrow$
& $S_m\uparrow$ & $F_\beta^w\uparrow$ & $E_{\phi}\uparrow$ & $M\downarrow$ \\
\midrule
SAM-Adapter
& 0.847 & 0.765 & 0.873 & 0.070
& 0.883 & 0.801 & 0.918 & 0.025 \\
SAM2-Adapter
& 0.877 & 0.805 & 0.906 & 0.054
& 0.907 & 0.845 & 0.945 & 0.019 \\
SAM3-Adapter
& \second{0.915} & \second{0.856} & \second{0.946} & \second{0.034}
& \second{0.924} & \second{0.855} & \second{0.960} & \second{0.015} \\
Ours
& \best{0.916} & \best{0.879} & \best{0.952} & \best{0.032}
& \best{0.929} & \best{0.889} & \best{0.967} & \best{0.013}\\
\bottomrule
\end{tabular*}
\end{table}

\noindent\textbf{Qualitative analysis.}
The visual comparisons in Fig.~\ref{fig:ablation-vis} are consistent with the quantitative findings. The FPN baseline often produces incomplete masks and false-positive responses in cluttered backgrounds. Internal restoration improves object localization and structural completeness by recovering high-frequency cues before feature projection, but some subtle boundaries may remain indistinct. External compensation enhances local contours and fine structures; without sufficient semantic guidance, however, it may also amplify irrelevant textures. The full configuration effectively integrates structural recovery, high-resolution detail compensation, and semantic purification, resulting in more complete segmentation result.

\noindent\textbf{Comparison with SAM-Adapter.}
Unlike SAM-Adapter approaches~\citep{chen2023sam}, which primarily adapt pretrained representations through lightweight encoder-side modules, our method explicitly targets the encoder-to-FPN transmission path, where boundary-relevant high-frequency information is substantially attenuated. For a fair parameter-efficient comparison, SAM-Adapter and SAM2-Adapter are evaluated using their official weights, while SAM3-Adapter is reproduced under the same training and inference settings as our method, with the main image encoder frozen. As shown in Table~\ref{tab:sam_adapter}, adopting stronger SAM backbones consistently improves adapter-based baselines. Nevertheless, our method still outperforms SAM3-Adapter on both two datasets. Specifically, it improves $S_m$/$F_\beta^w$/$E_\phi$ by 0.001/0.023/0.006 on CAMO and by 0.005/0.034/0.007 on COD10K, while reducing MAE by 0.002 on both datasets. The more pronounced gains in $F_\beta^w$ and MAE indicate improved foreground integrity and lower pixel-wise prediction errors. These results support the effectiveness of explicitly restoring high-frequency transmission for boundary-sensitive segmentation, beyond generic encoder-side adaptation.

\FloatBarrier
\section{Conclusion and Limitations}
This paper investigates the fine-grained boundary segmentation problem of the SAM3 model in complex scenes. Frequency domain analysis reveals a high-frequency transmission bottleneck, with uneven transmission of boundary-related cues between SimpleFPN branches. Therefore, we propose a parameter-efficient semantically guided high-frequency transmission recovery method, which includes complementary internal and external paths. The internal path recovers structural cues from shallow encoder features, while the external path extracts image domain prior information to optimize high-resolution FPN features. A shared semantically guided sanitization mechanism selectively filters high-frequency responses using deep semantic prototypes, thereby suppressing background noise and anomalous activations. Experiments on camouflage, glass, and transparent object segmentation datasets demonstrate that this method effectively improves fine-grained segmentation performance in scenes with blurred boundaries.
Nevertheless, the underlying root causes of this bottleneck remain not fully understood. Moreover, the reliability of the prototype selection mechanism may diminish when foreground responses are weak or background activations are strong. Additionally, the specific contributions of different modules have not yet been fully decoupled. Future research will explore more adaptive semantic selection strategies and more robust methods for frequency-domain representation.

\section*{Acknowledgments}
This work was supported by the New Generation Artificial
Intelligence-National Science and Technology Major Project
(No. 2025ZD0122703), the National Natural Science Foundation
of China (No. 62672424, No. U22B2051, No. U25B2066,
No. 62302411), and the Xiamen Municipal Science and
Technology Bureau, China (3502ZC-QXT2024009).

\renewcommand{\bibfont}{\small\raggedright}
\bibliographystyle{unsrtnat}
\bibliography{references}

\end{document}